\pdfoutput=1
\documentclass[11pt]{article}

\usepackage{ideogram}
\usepackage{listings}
\usepackage[numbers,sort&compress]{natbib}
\usepackage[colorlinks=true,linkcolor=idaccent,citecolor=idaccent,urlcolor=idaccent]{hyperref}
\hypersetup{pdftitle={Ideogram 4.0 Technical Details: Open model at the forefront of design},pdfauthor={Ideogram AI}}
\makeatletter\g@addto@macro\UrlBreaks{\do\a\do\b\do\c\do\d\do\e\do\f\do\g\do\h\do\i\do\j\do\k\do\l\do\m\do\n\do\o\do\p\do\q\do\r\do\s\do\t\do\u\do\v\do\w\do\x\do\y\do\z\do\A\do\B\do\C\do\D\do\E\do\F\do\G\do\H\do\I\do\J\do\K\do\L\do\M\do\N\do\O\do\P\do\Q\do\R\do\S\do\T\do\U\do\V\do\W\do\X\do\Y\do\Z\do\0\do\1\do\2\do\3\do\4\do\5\do\6\do\7\do\8\do\9\do\-}\makeatother

\lstdefinestyle{json}{
  basicstyle=\ttfamily\scriptsize,
  breaklines=true,
  breakatwhitespace=true,
  columns=fullflexible,
  keepspaces=true,
  frame=single,
  framesep=5pt,
  rulecolor=\color{idtint},
  backgroundcolor=\color{idtint},
  literate={—}{{---}}1,
}

\title{Ideogram 4.0 Technical Details}
\subtitle{Open model at the forefront of design}
\shorttitle{Ideogram 4.0 Technical Details}
\titlelinks{\href{https://ideogram.ai}{ideogram.ai}\quad\textbar\quad
  Weights: \href{https://huggingface.co/collections/ideogram-ai/ideogram-4}{Hugging Face}\quad\textbar\quad
  Code: \href{https://github.com/ideogram-oss/ideogram4}{GitHub}}

\begin{document}
\maketitle

\begin{center}
  \includegraphics[width=0.24\linewidth]{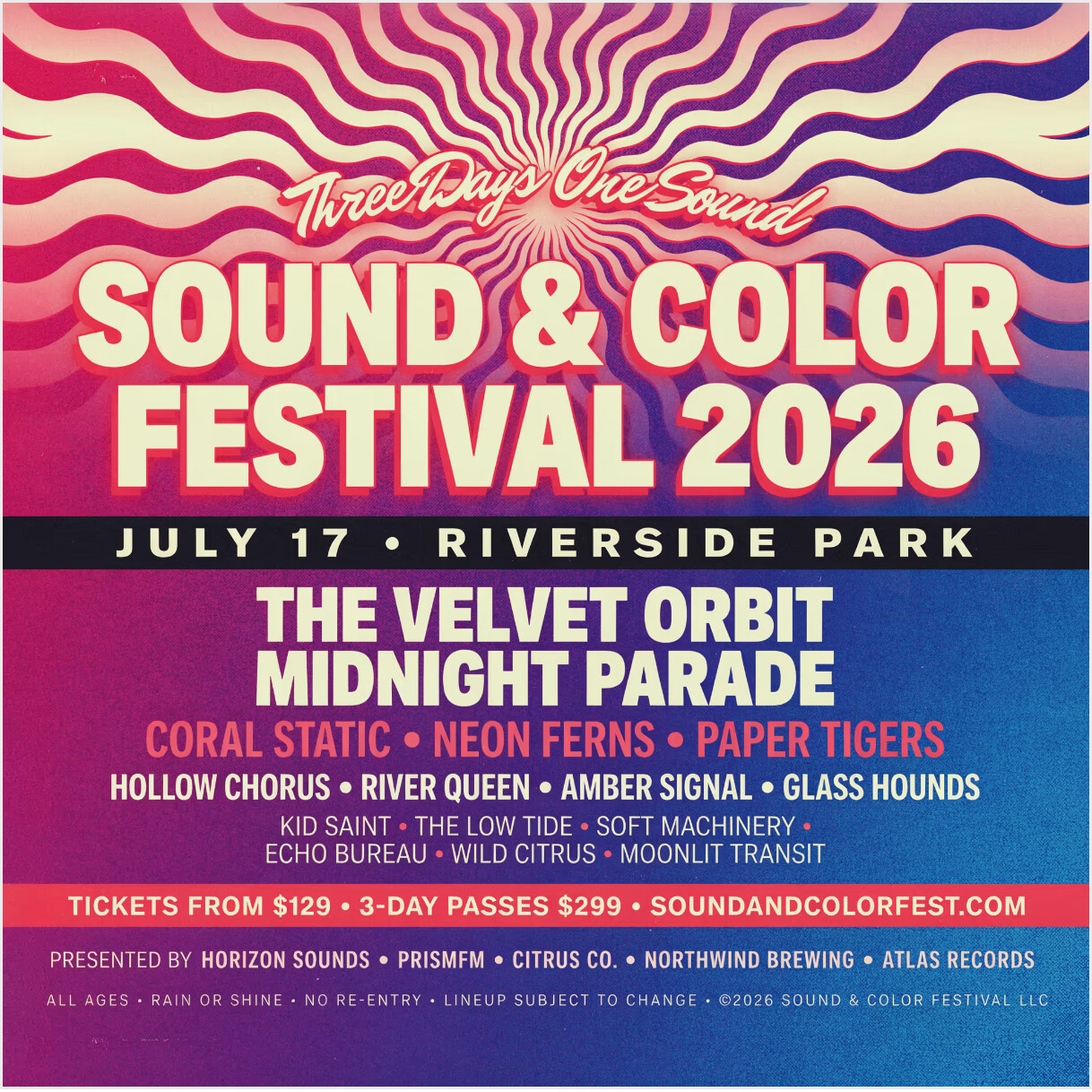}\hfill
  \includegraphics[width=0.24\linewidth]{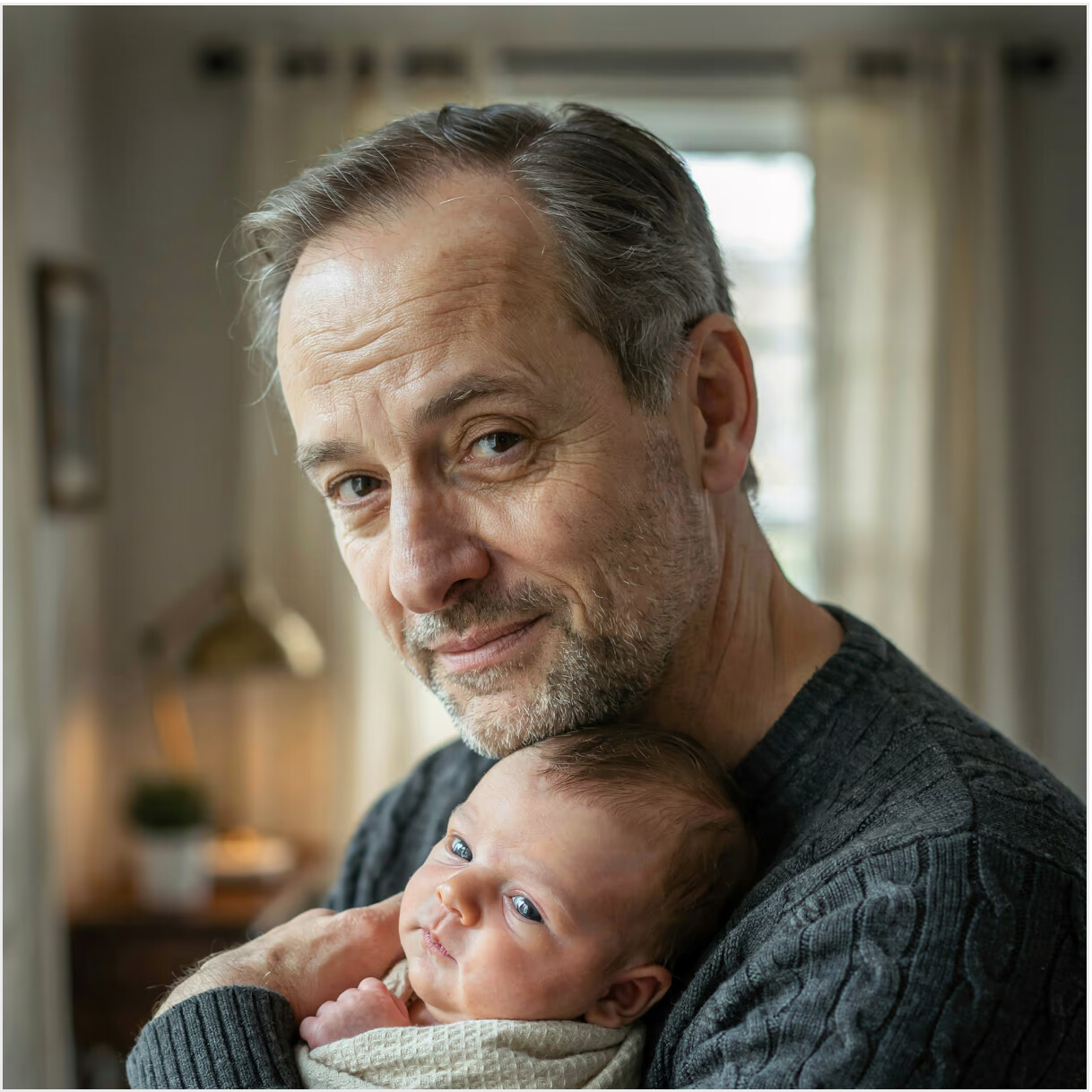}\hfill
  \includegraphics[width=0.24\linewidth]{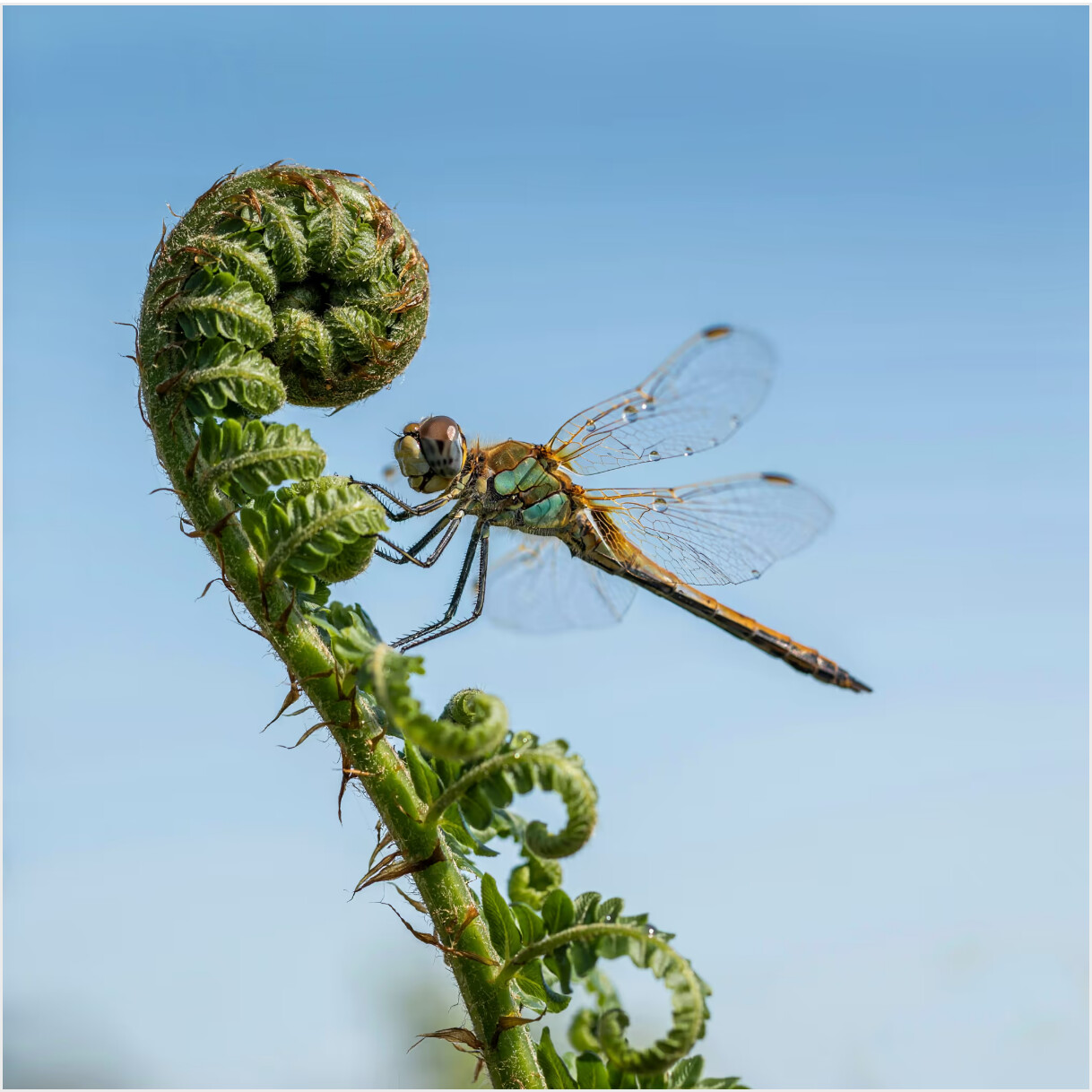}\hfill
  \includegraphics[width=0.24\linewidth]{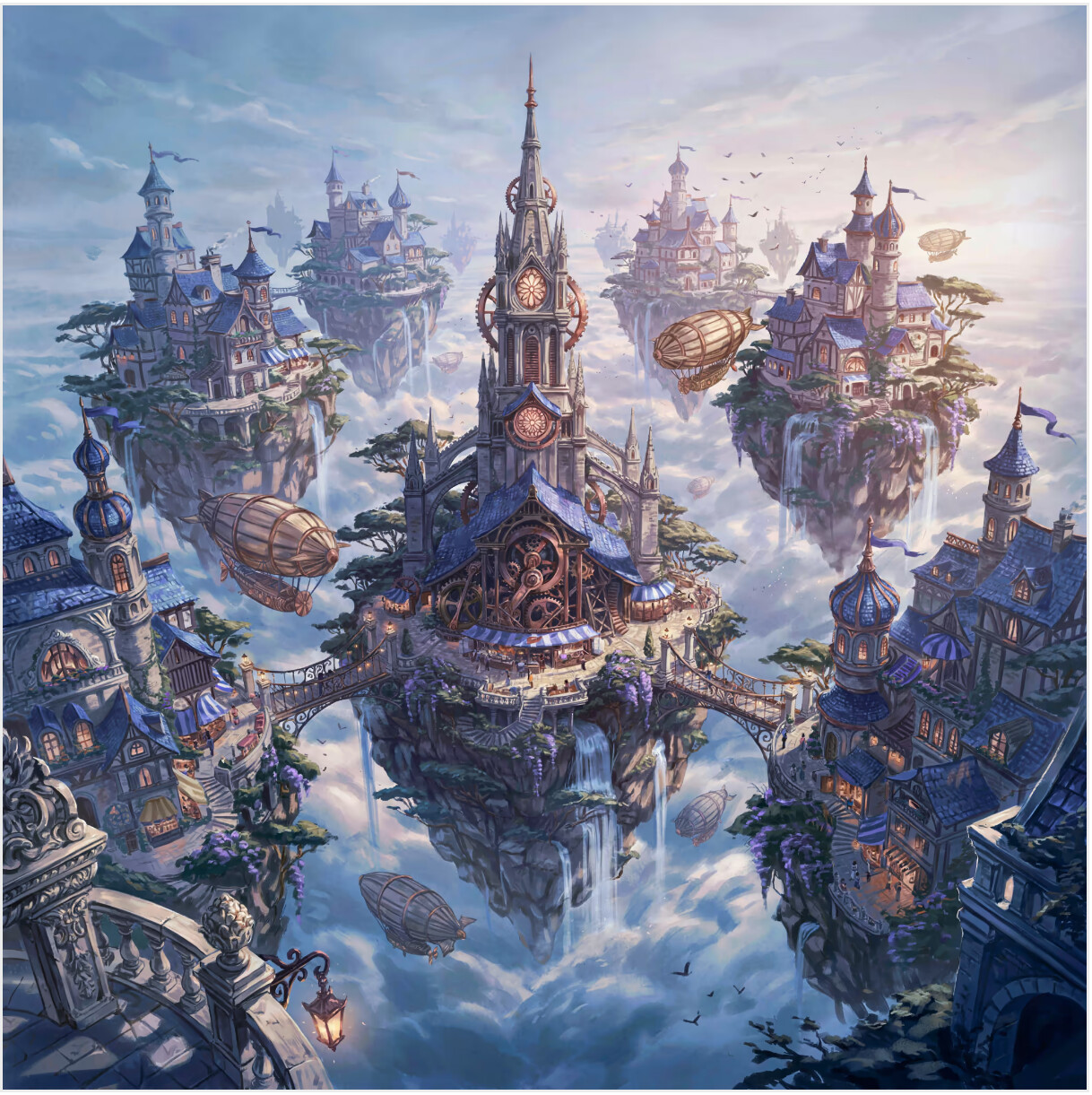}
  \captionof{figure}{Samples from Ideogram 4.0: typography, portrait, macro and
  illustration. More samples and their prompts are in Section~\ref{sec:qual}.}
  \label{fig:teaser}
\end{center}

\begin{abstract}
We present Ideogram 4.0, our first open-weight foundation model: a 9.3B-parameter
single-stream Diffusion Transformer (DiT) for text-to-image generation, trained from
scratch. Text and image tokens share one self-attention sequence across 34 transformer
layers. Two design choices distinguish it from peer open-weight releases. First, the text
encoder is a vision-language model, Qwen3-VL-8B-Instruct, and the DiT consumes hidden
states from 13 of its intermediate layers concatenated along the feature dimension.
Second, the model is trained exclusively on structured JSON captions with per-element
descriptions, a style block, and optional bounding boxes and color palettes, and the
reference pipeline validates every prompt against the same schema at inference time.
We also introduce an asymmetric classifier-free guidance scheme whose unconditional
branch drops the text tokens entirely. Ideogram 4.0 reaches 0.69 mIoU on 7Bench layout
control, 0.97 English OCR accuracy on X-Omni text rendering, 0.76 on SpatialGenEval and
0.89 on the PRISM-Bench alignment track, and ranks second of nine pipelines (first among
open-weight models) in a blind designer-preference study. Weights (fp8 and nf4) and
inference code are publicly available.
\end{abstract}

\section{Introduction}

Recent open-weight text-to-image releases have converged on a single self-attention
sequence over text and image tokens~\citep{hunyuanimage3,zimage,hidreamo1}. Ideogram 4.0
follows the same pattern: text and image tokens share the same projections at every layer
of a 34-layer DiT. Two design choices distinguish it from peer releases.

First, the text encoder is Qwen3-VL-8B-Instruct~\citep{qwen3vl}, a vision-language model,
and the DiT consumes hidden states from 13 of its intermediate layers concatenated along
the feature dimension, instead of a single hidden state~\citep{flux2,qwenimage} or no
external encoder at all~\citep{hunyuanimage3,hidreamo1}.

Second, the model is trained exclusively on structured JSON captions~\citep{fibo} with
per-element styling and optional bounding boxes and color palettes. The reference
inference pipeline parses every prompt as JSON and validates it against the schema before
generation, so the model sees the same input format at training and inference time.

The model weights, inference code, prompting guide and sampler presets are publicly
available:
\begin{itemize}
  \item Weights: \url{https://huggingface.co/collections/ideogram-ai/ideogram-4}
  \item Code: \url{https://github.com/ideogram-oss/ideogram4}
\end{itemize}

\section{Architecture}
\label{sec:arch}

\begin{figure}[htbp]
  \centering
  \includegraphics[width=\linewidth]{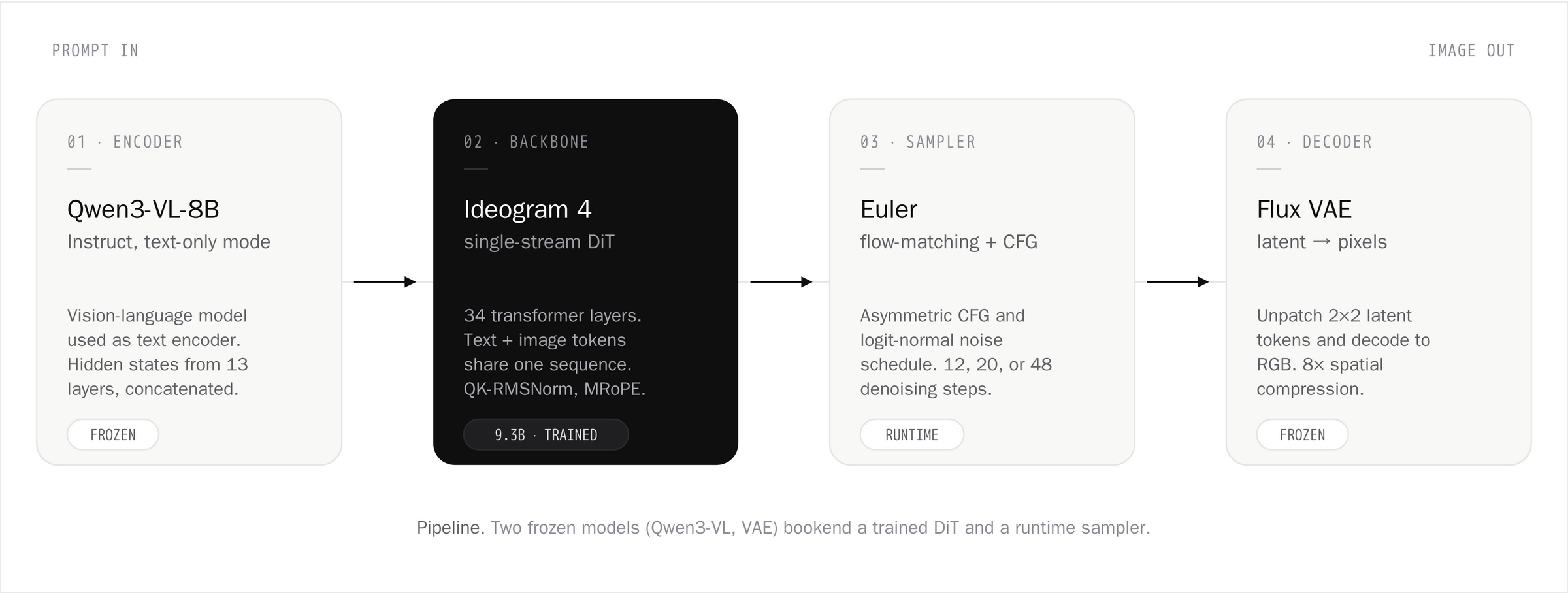}
  \caption{End-to-end inference pipeline. The 9.3B-parameter DiT is the only trained
  component; the text encoder and the VAE are reused frozen.}
  \label{fig:pipeline}
\end{figure}

The pipeline (Figure~\ref{fig:pipeline}) has four components: a frozen vision-language
text encoder, the trainable single-stream Diffusion Transformer~\citep{dit}, a
flow-matching Euler sampler with asymmetric classifier-free guidance, and a frozen KL
autoencoder~\citep{ldm} that decodes latents to pixels. The 9.3B-parameter DiT is the only
trained component. Table~\ref{tab:spec} lists its configuration.

\begin{table}[htbp]
  \centering
  \caption{Ideogram 4.0 model specification.}
  \label{tab:spec}
  \begin{tabular}{ll}
    \toprule
    Field & Value \\
    \midrule
    Parameters & 9.3B \\
    Embedding dimension & 4608 \\
    Layers & 34 \\
    Attention heads & 18 \\
    MLP intermediate size & 12,288 (SwiGLU) \\
    AdaLN dimension & 512 \\
    RoPE $\theta$ & 5,000,000 \\
    MRoPE sections & (24, 20, 20) \\
    Latent channels & $32 \times 2^2 = 128$ \\
    Max text tokens & 2048 \\
    Resolution range & 256--2048 px per side, flexible aspect ratio \\
    Released quantizations & fp8, nf4 \\
    Sampler & Euler flow matching, asymmetric CFG \\
    \bottomrule
  \end{tabular}
\end{table}

\paragraph{Text encoder.} The text encoder is Qwen3-VL-8B-Instruct~\citep{qwen3vl} used in
text-only mode. The DiT consumes hidden states from 13 of its intermediate layers,
concatenated along the feature dimension, instead of a single hidden slice.

\paragraph{Diffusion Transformer.} The DiT is 34 transformer blocks operating on one
sequence of text and image latent tokens. Each block uses self-attention with
QK-RMSNorm~\citep{vit22b}, a 3D multimodal rotary position embedding
(MRoPE)~\citep{roformer,qwen2vl} that places text and image tokens in one positional frame,
and a SwiGLU~\citep{glu} MLP. AdaLN~\citep{dit} conditioned on the flow-matching timestep
modulates the attention and MLP residual paths in every block.

\paragraph{Autoencoder.} Images are encoded with the frozen FLUX VAE (8$\times$ spatial
compression, 32 latent channels); $2\times2$ latent patches form the 128-dimensional image
tokens, which are unpatched and decoded to RGB after sampling.

\paragraph{Training objective.} The model is trained with flow
matching~\citep{flowmatching,rectifiedflow}: the DiT predicts a velocity field
$v(z_t, t)$ that defines an ODE from pure noise to a clean latent. At inference, an Euler
sampler integrates this ODE over a logit-normal noise schedule~\citep{sd3} whose mean
adjusts automatically with resolution.

\section{Sampling with asymmetric classifier-free guidance}
\label{sec:cfg}

Classifier-free guidance~\citep{cfg} combines a conditional pass (text and image latents)
with an unconditional pass. Ideogram 4.0 makes the unconditional pass asymmetric: it
drops the text tokens entirely instead of replacing them with padding, so the
unconditional pass runs only over image tokens. The two branches can also be tuned
independently, which lets us schedule prompt adherence and image quality separately
across the sampling trajectory.

We release three sampler presets. \texttt{V4\_QUALITY\_48} runs 45 steps at guidance
weight 7 followed by 3 polish steps at guidance weight 3 near $t=0$. The shorter
\texttt{V4\_DEFAULT\_20} and \texttt{V4\_TURBO\_12} presets follow the same shape with two
and one polish steps respectively. The polish tail tightens fine detail without
over-saturating the global composition.

\section{Structured JSON prompting}
\label{sec:json}

The model is trained exclusively on structured JSON captions~\citep{fibo}. Each training
caption exhaustively describes every element in the image, with a style block and
optional bounding boxes and color palettes. Training and inference share one prompt
format, and the more relationships each caption pins down, the more grounded supervision
the model extracts per training pair. The reference pipeline validates every prompt
against the JSON schema before generation and rejects inputs that do not parse.
Listing~\ref{lst:sailboat} shows an example; Appendix~\ref{app:prompts} gives two more.

\begin{lstlisting}[style=json,float=htbp,caption={An example structured prompt.},label={lst:sailboat}]
{
  "high_level_description": "A cinematic 35mm film photograph of a lone wooden sailboat on a glassy lake at sunset, the boat on a right-third vertical with the horizon at the lower third, in a cool muted blue palette.",
  "style_description": {
    "aesthetics": "Cinematic, minimal, serene, quiet stillness.",
    "lighting": "Cool overcast dusk light with a small warm sun low at the horizon; muted and low-contrast.",
    "photo": "35mm motion-picture film still, 16:9 framing, subtle grain, slightly desaturated.",
    "medium": "Photograph.",
    "color_palette": ["#1B3A5C", "#5B8FB9"]
  },
  "compositional_deconstruction": {
    "background": "Windless evening on a wide lake; horizon at the lower third. Dusty blue-violet sky with a small amber sun at the horizon and a thin gold streak across the glassy teal water. Subtle 35mm grain.",
    "elements": [
      { "type": "obj", "bbox": [380, 590, 660, 720],
        "desc": "Lone wooden sailboat on the right-third vertical in the midground, dark varnished hull and a single tall mast with a slack white sail hanging limp in the still air. No visible crew." },
      { "type": "obj",
        "desc": "Mirror-perfect reflection of the sailboat and its mast doubling straight down into the glassy teal water directly beneath the hull." },
      { "type": "obj",
        "desc": "Out-of-focus reed tips slicing into the lower-left foreground, soft dark blades against the teal water, blurred from proximity to the camera." }
    ]
  }
}
\end{lstlisting}

The format exposes three controls that a plain-text prompt does not:
\begin{itemize}
  \item \textbf{Color palette conditioning.} Up to 16 hex colors per image (and 5 per
  element) steer the dominant colors directly rather than through descriptive language.
  \item \textbf{Bounding-box layout.} Any element can be placed by a bounding box
  $[y_{\min}, x_{\min}, y_{\max}, x_{\max}]$ in 0--1000 normalized coordinates, with the
  origin at the top-left. The model honors the boxes through the shared MRoPE positional
  space.
  \item \textbf{Typed text elements.} A \texttt{text} element carries the literal string
  to render and a separate visual description of its styling. This is the mechanism
  behind multi-line, multi-font in-image text.
\end{itemize}

\section{Evaluation}
\label{sec:eval}

We evaluate Ideogram 4.0 on five capabilities against the strongest closed models
(GPT Image 2, Nano Banana 2) and leading open-weight releases. Table~\ref{tab:headline}
summarizes the headline scores.

\begin{table}[htbp]
  \centering
  \caption{Ideogram 4.0 headline scores. All numbers were measured by us.}
  \label{tab:headline}
  \begin{tabular}{llll}
    \toprule
    Capability & Benchmark & Metric & Score \\
    \midrule
    Layout control & 7Bench~\citep{7bench} & mIoU & 0.69$^{\dagger}$ \\
    Text rendering & X-Omni~\citep{xomni} & English OCR accuracy & 0.97 \\
    Spatial reasoning & SpatialGenEval~\citep{spatialgeneval} & Accuracy$^{*}$ & 0.76 \\
    Prompt alignment & PRISM-Bench~\citep{prismbench} & Alignment track & 0.89 \\
    \bottomrule
  \end{tabular}

  \smallskip
  \footnotesize $^{*}$Combining the spatial-relationship and basic-object question
  splits, judged with gemini-2.5-flash (see text).
  $^{\dagger}$With Magic Prompt on.
\end{table}

\paragraph{Protocol notes.} 7Bench measures how tightly generated objects sit inside their
requested bounding boxes (mIoU). X-Omni measures English OCR accuracy on in-image text.
PRISM-Bench's alignment track measures prompt following on long, compositional inputs.
We judge SpatialGenEval with gemini-2.5-flash instead of the leaderboard's
Qwen2.5-VL-72B; the same judge is applied to every model, so cross-model comparisons
remain consistent, but our absolute SpatialGenEval numbers are not directly comparable to
the public leaderboard.

\begin{figure}[htbp]
  \centering
  \includegraphics[width=0.72\linewidth]{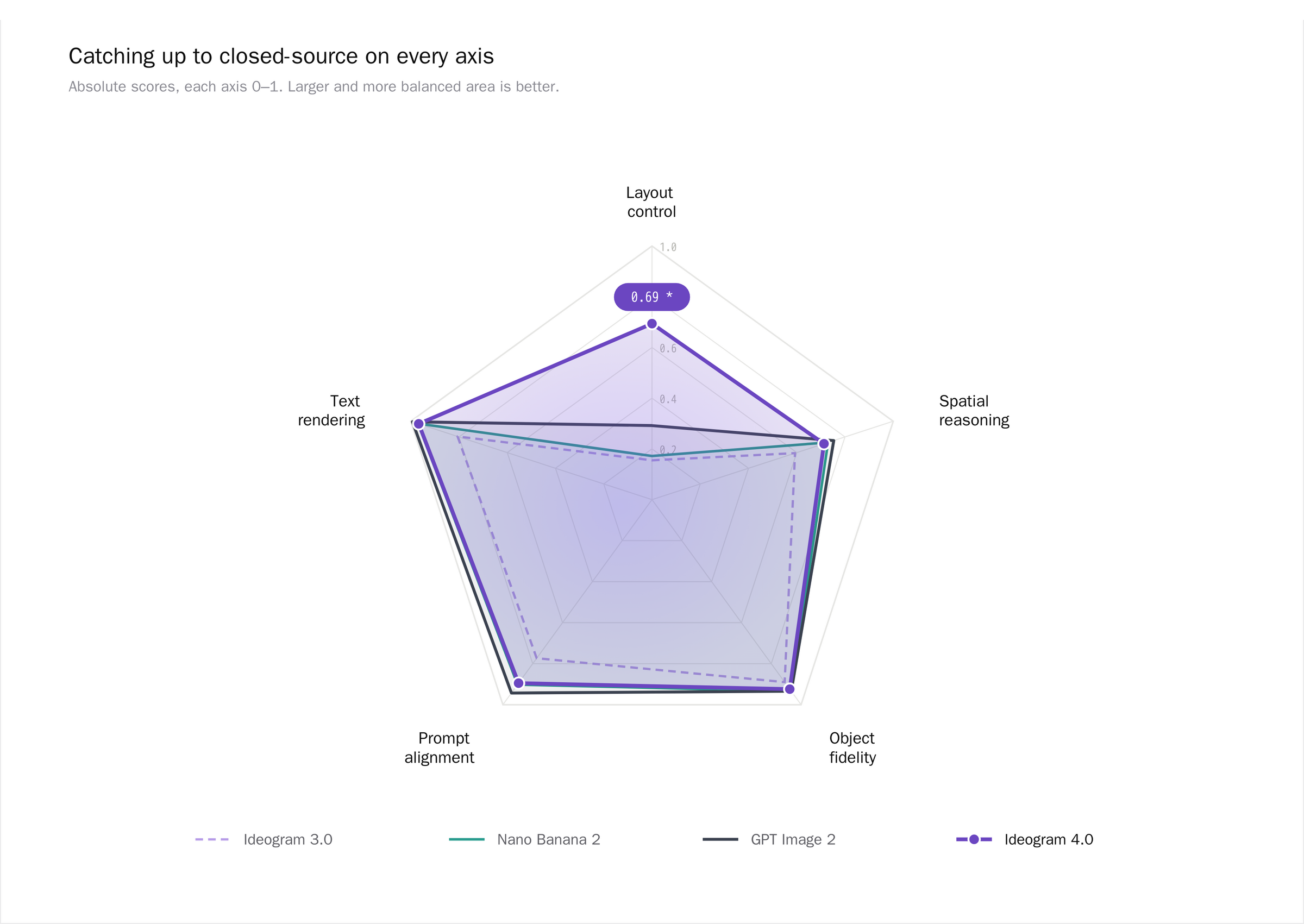}
  \caption{Five-axis capability comparison with leading closed models and Ideogram 3.0.
  Layout control = 7Bench mIoU; spatial reasoning = SpatialGenEval spatial accuracy
  (8 spatial questions); object fidelity = SpatialGenEval basic-object accuracy; prompt
  alignment = PRISM-Bench alignment track; text rendering = X-Omni English OCR.
  $^{*}$With Magic Prompt on.}
  \label{fig:radar}
\end{figure}

\begin{figure}[htbp]
  \centering
  \includegraphics[width=0.85\linewidth]{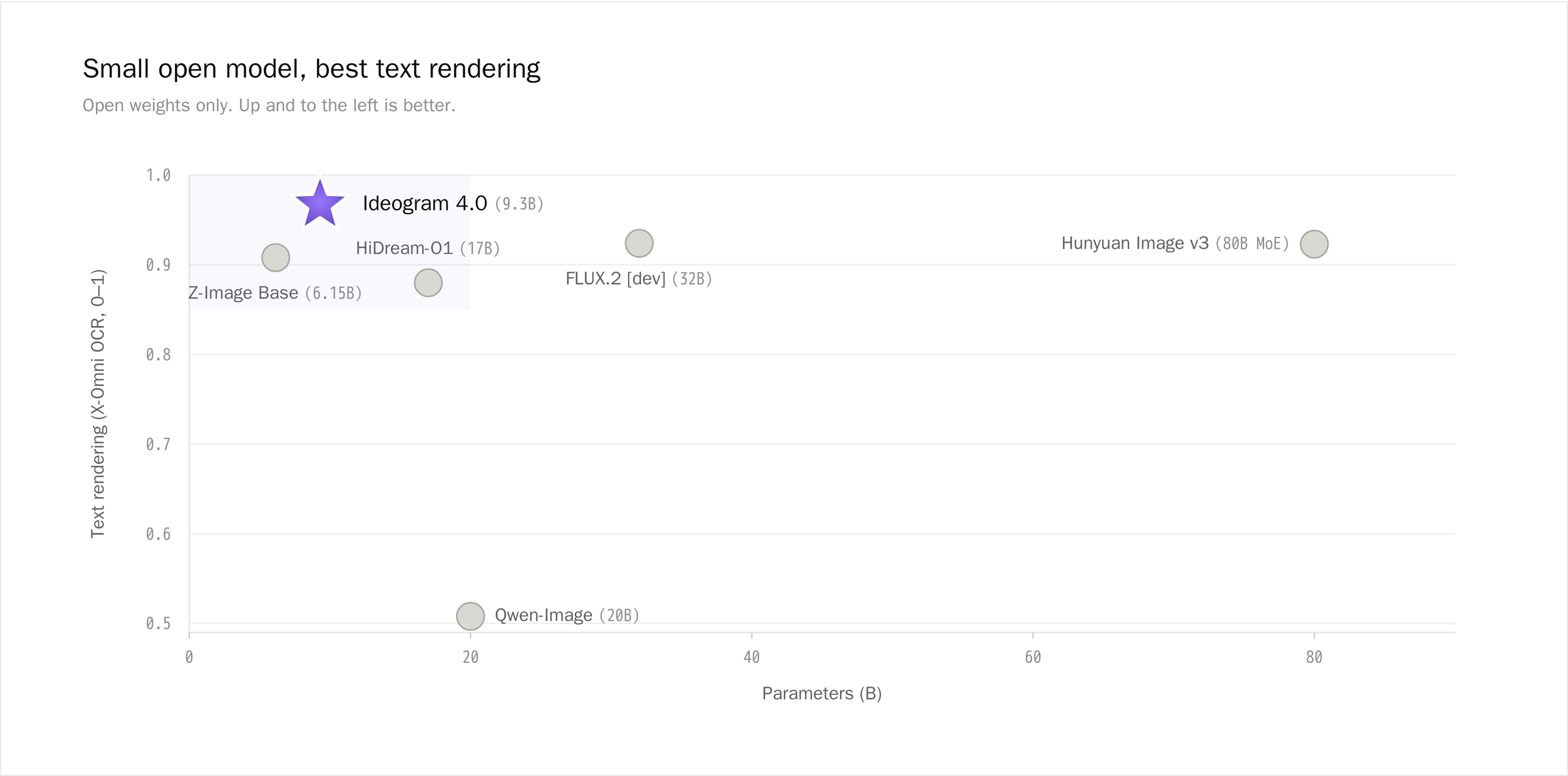}
  \caption{Parameter efficiency on text rendering (X-Omni English OCR), open-weight models
  only. Hunyuan Image v3 has 80B total parameters with about 13B active per token.}
  \label{fig:params}
\end{figure}

\begin{figure}[htbp]
  \centering
  \includegraphics[width=0.85\linewidth]{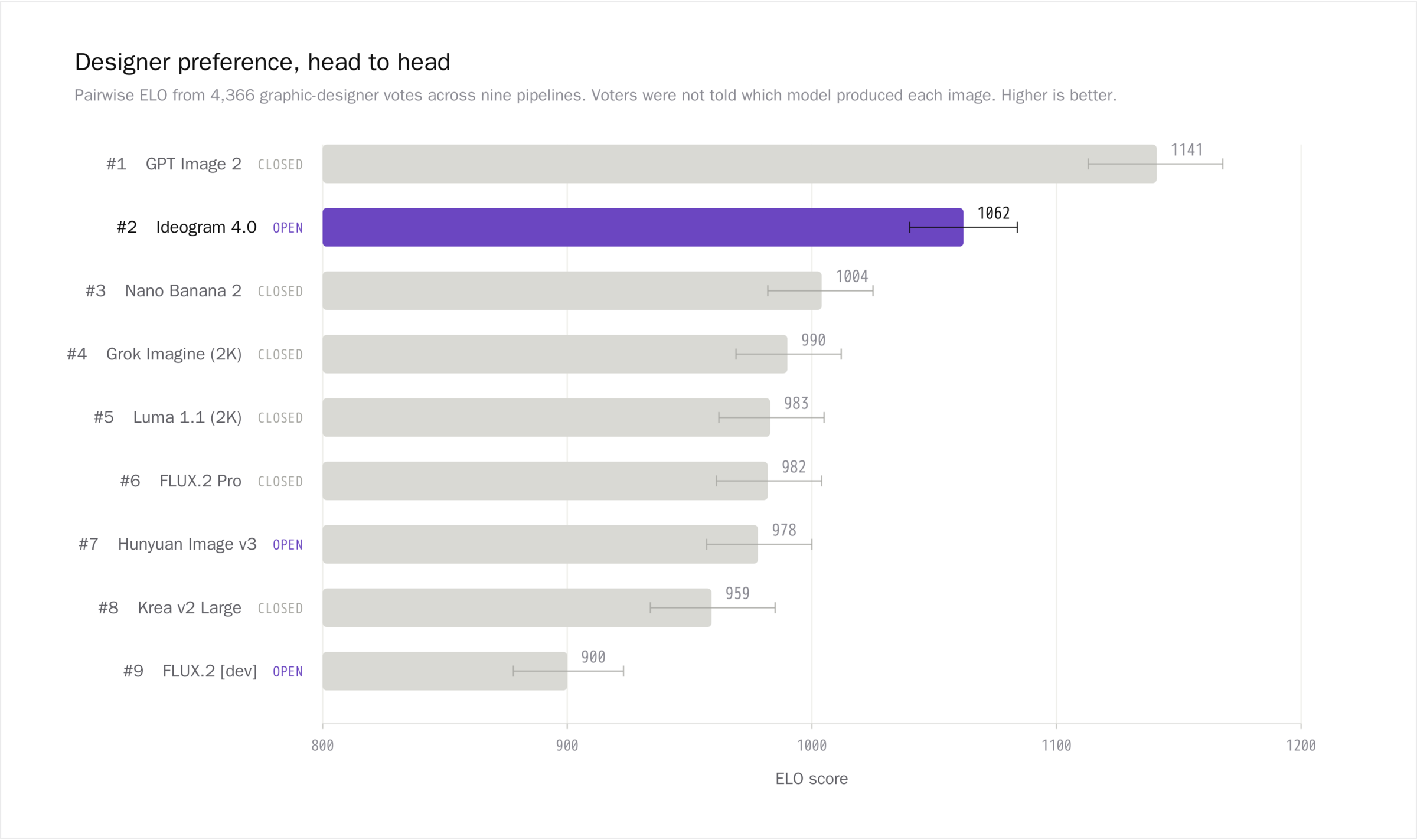}
  \caption{Designer-preference ELO from a blind internal arena. The error bar on each bar
  marks the 95\% confidence interval.}
  \label{fig:elo}
\end{figure}

\paragraph{Designer preference.} We ran an internal pairwise arena in which graphic
designers pick the better of two generations without being told which model produced
either image. Figure~\ref{fig:elo} shows ELO scores from 4,366 votes across nine
pipelines. Ideogram 4.0 places second overall (1062) behind GPT Image 2 (1141) and first
among open-weight models.

\section{Qualitative results}
\label{sec:qual}

\begin{figure}[p]
  \centering
  \begin{subfigure}{0.32\linewidth}\includegraphics[width=\linewidth]{figures/ex01.jpg}\caption{}\end{subfigure}\hfill
  \begin{subfigure}{0.32\linewidth}\includegraphics[width=\linewidth]{figures/ex02.jpg}\caption{}\end{subfigure}\hfill
  \begin{subfigure}{0.32\linewidth}\includegraphics[width=\linewidth]{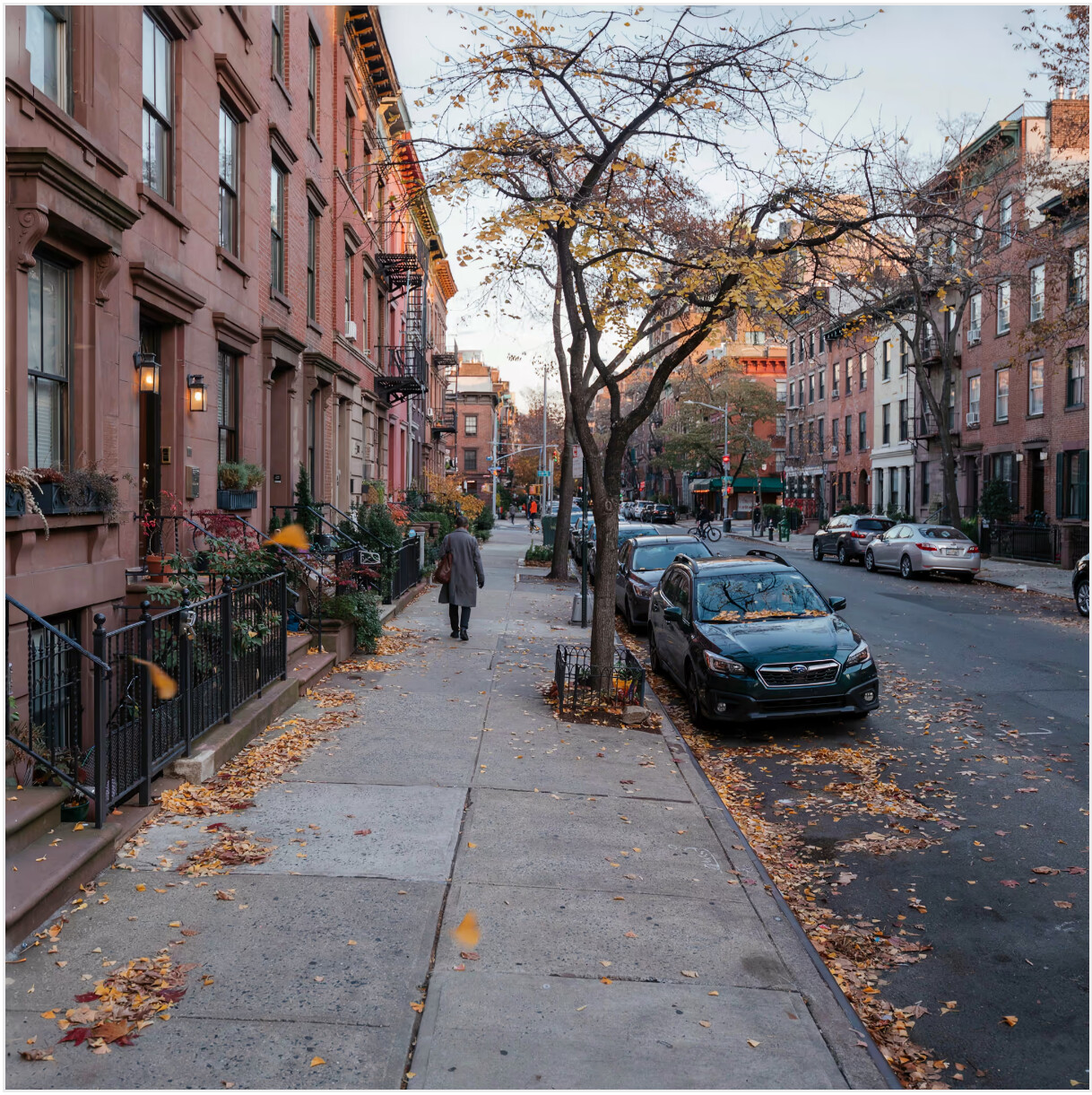}\caption{}\end{subfigure}

  \begin{subfigure}{0.32\linewidth}\includegraphics[width=\linewidth]{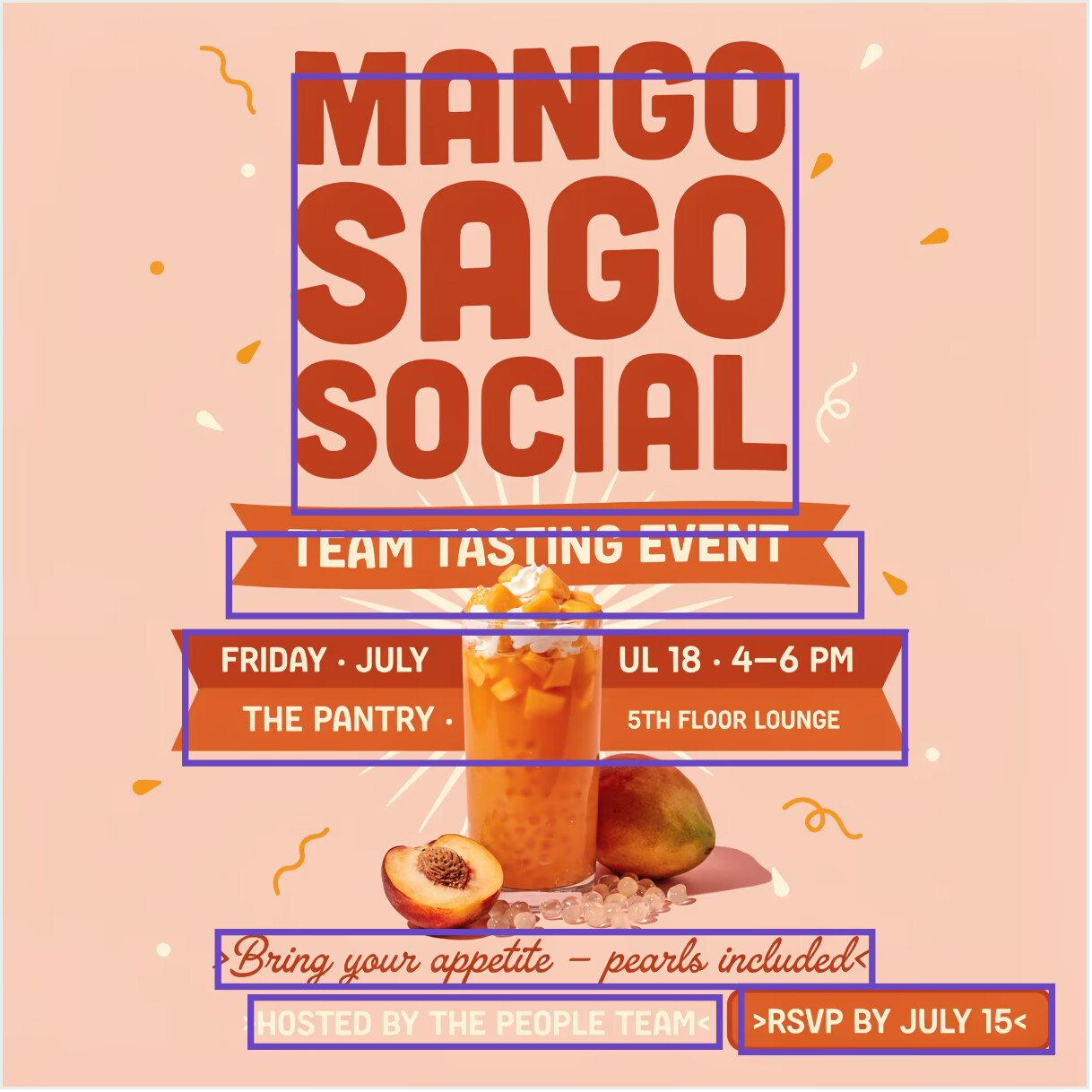}\caption{}\end{subfigure}\hfill
  \begin{subfigure}{0.32\linewidth}\includegraphics[width=\linewidth]{figures/ex05.jpg}\caption{}\end{subfigure}\hfill
  \begin{subfigure}{0.32\linewidth}\includegraphics[width=\linewidth]{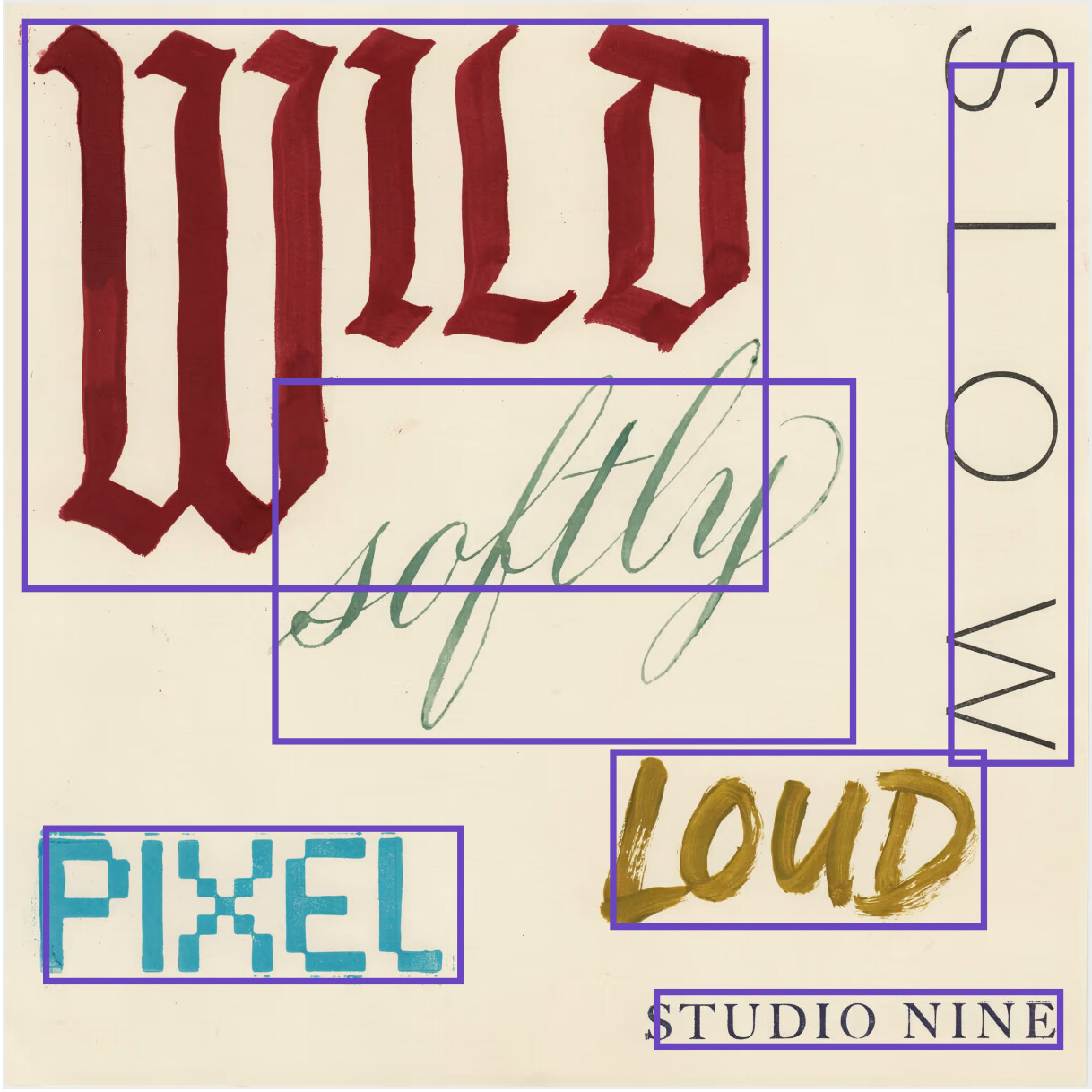}\caption{}\end{subfigure}

  \begin{subfigure}{0.32\linewidth}\includegraphics[width=\linewidth]{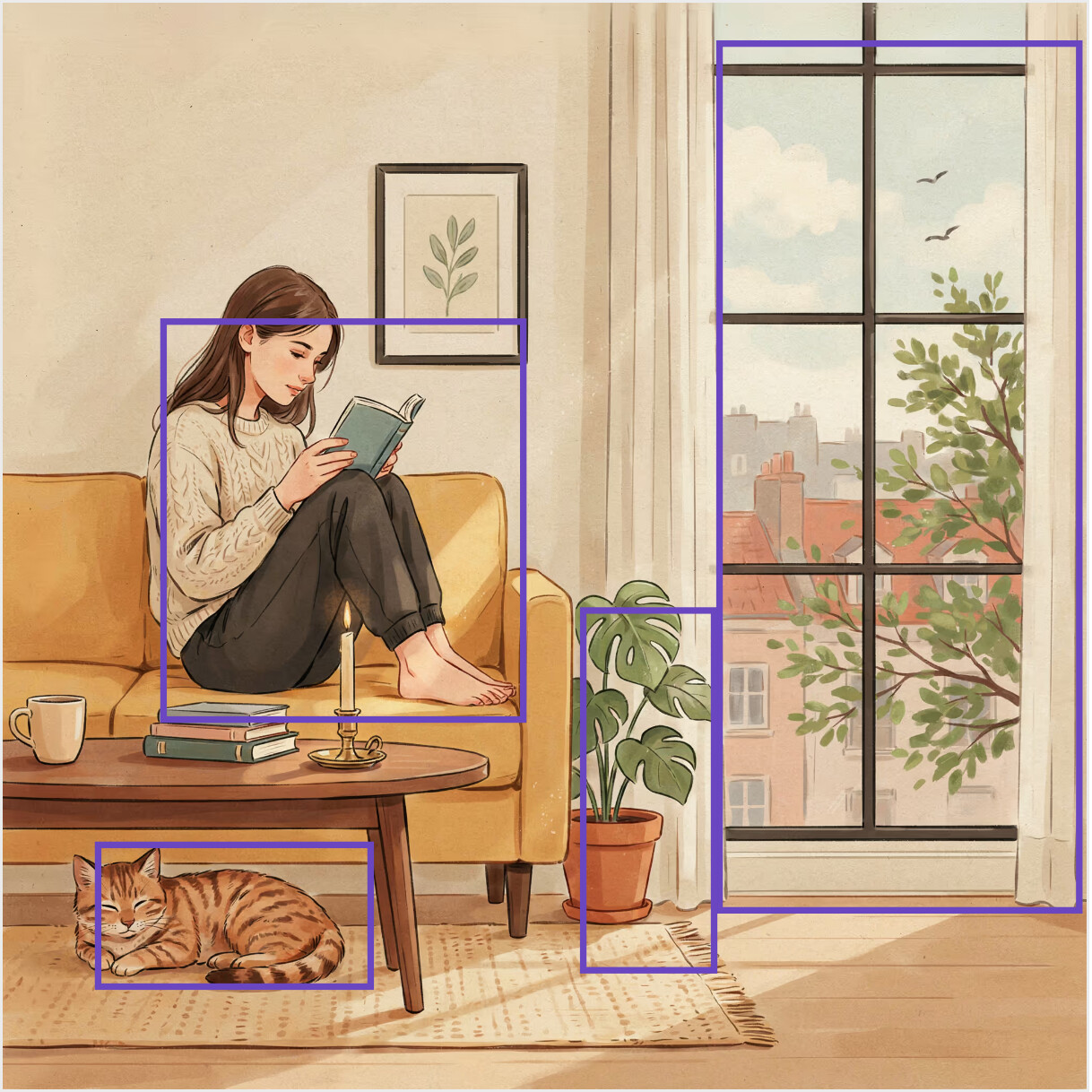}\caption{}\end{subfigure}\hfill
  \begin{subfigure}{0.32\linewidth}\includegraphics[width=\linewidth]{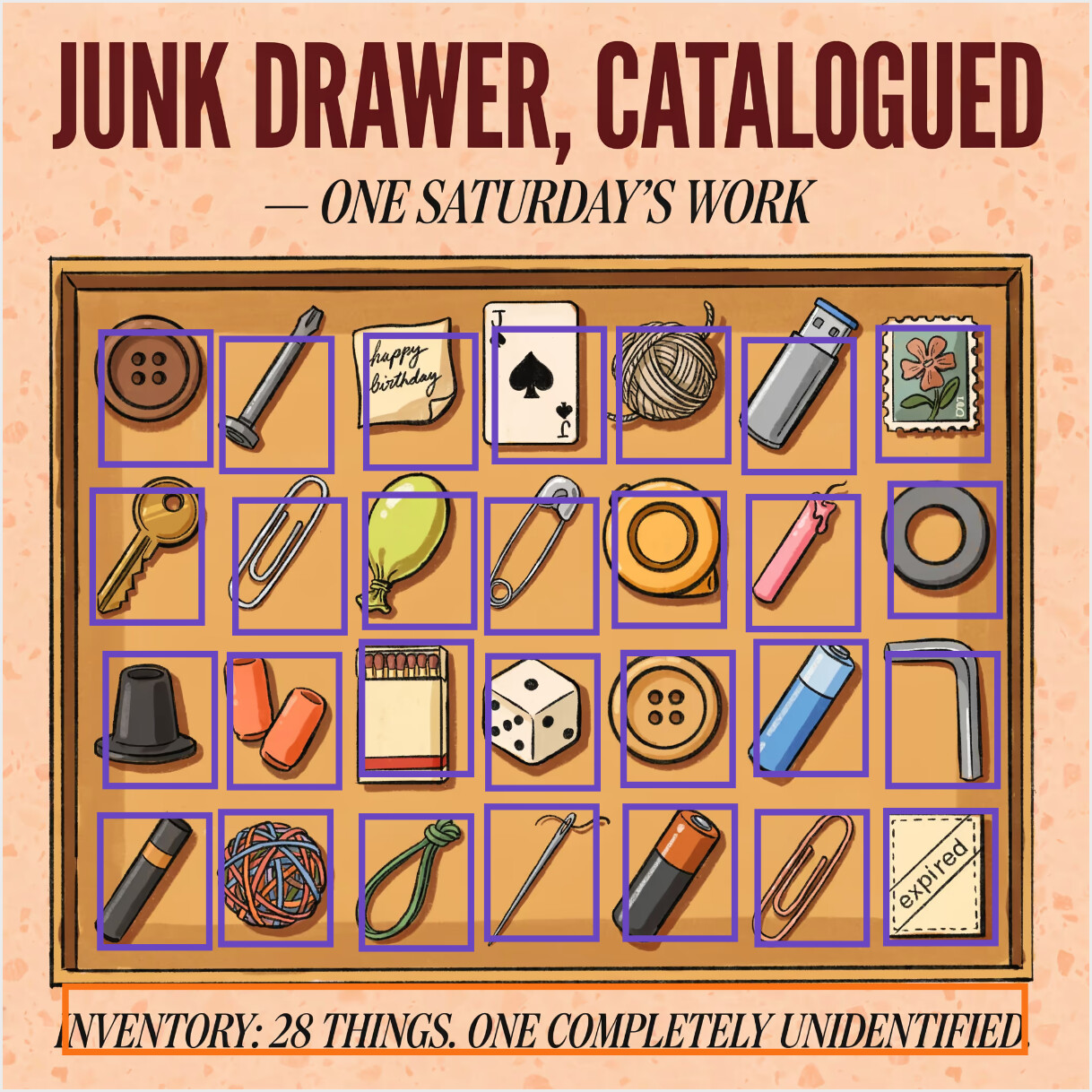}\caption{}\end{subfigure}\hfill
  \begin{subfigure}{0.32\linewidth}\includegraphics[width=\linewidth]{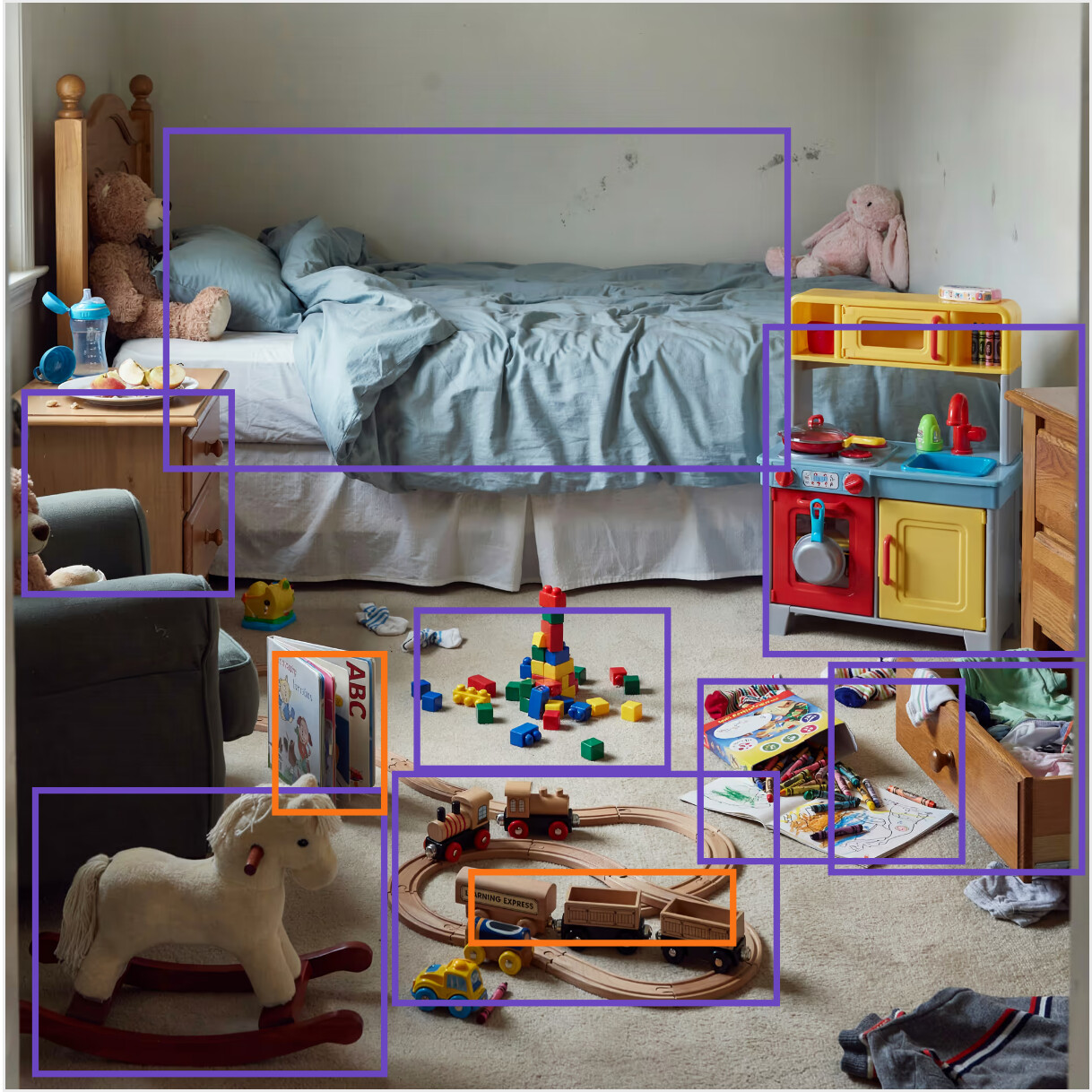}\caption{}\end{subfigure}
  \caption{Samples. Top row, detail and realism. Middle row, typography: (d) six text boxes
  anchor the title, subtitle, date, tagline, credit and RSVP; (e) multi-line text rendering;
  (f) six text boxes set each word at its own scale, position and rotation
  (prompt in Listing~\ref{lst:poster}). Bottom row, layout: (g) four object boxes place the
  woman, window, monstera and cat (prompt in Listing~\ref{lst:livingroom}); (h) 28 object
  boxes mark the items and one text box places the inventory line; (i) eight boxes place
  the room contents and two set the train label and book spine.}
  \label{fig:examples}
\end{figure}

\begin{figure}[htbp]
  \centering
  \begin{subfigure}{0.32\linewidth}\includegraphics[width=\linewidth]{figures/ex10.jpg}\caption{\#1B3A5C, \#5B8FB9}\end{subfigure}\hfill
  \begin{subfigure}{0.32\linewidth}\includegraphics[width=\linewidth]{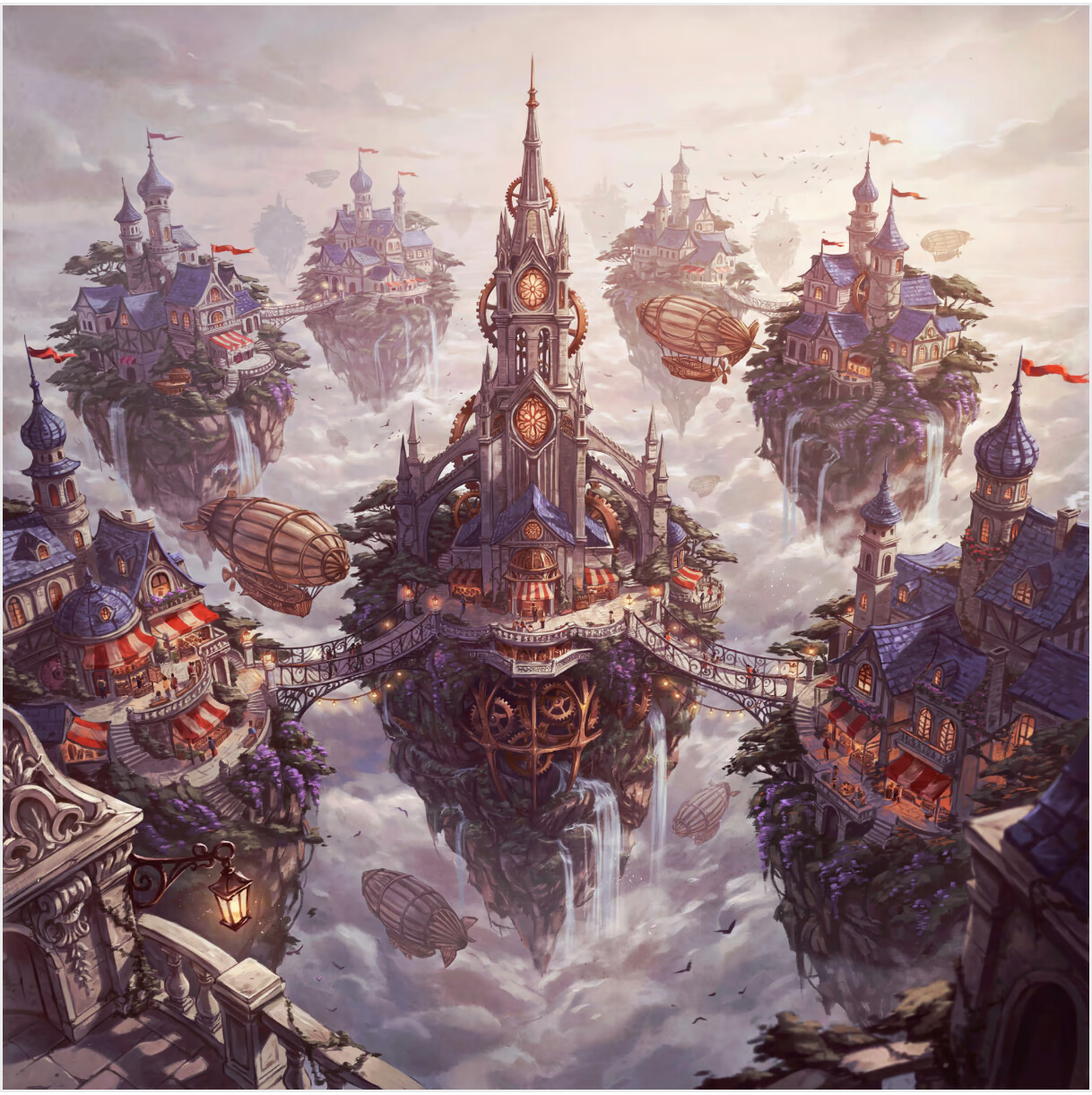}\caption{\#5C1B1B, \#C0392B}\end{subfigure}\hfill
  \begin{subfigure}{0.32\linewidth}\includegraphics[width=\linewidth]{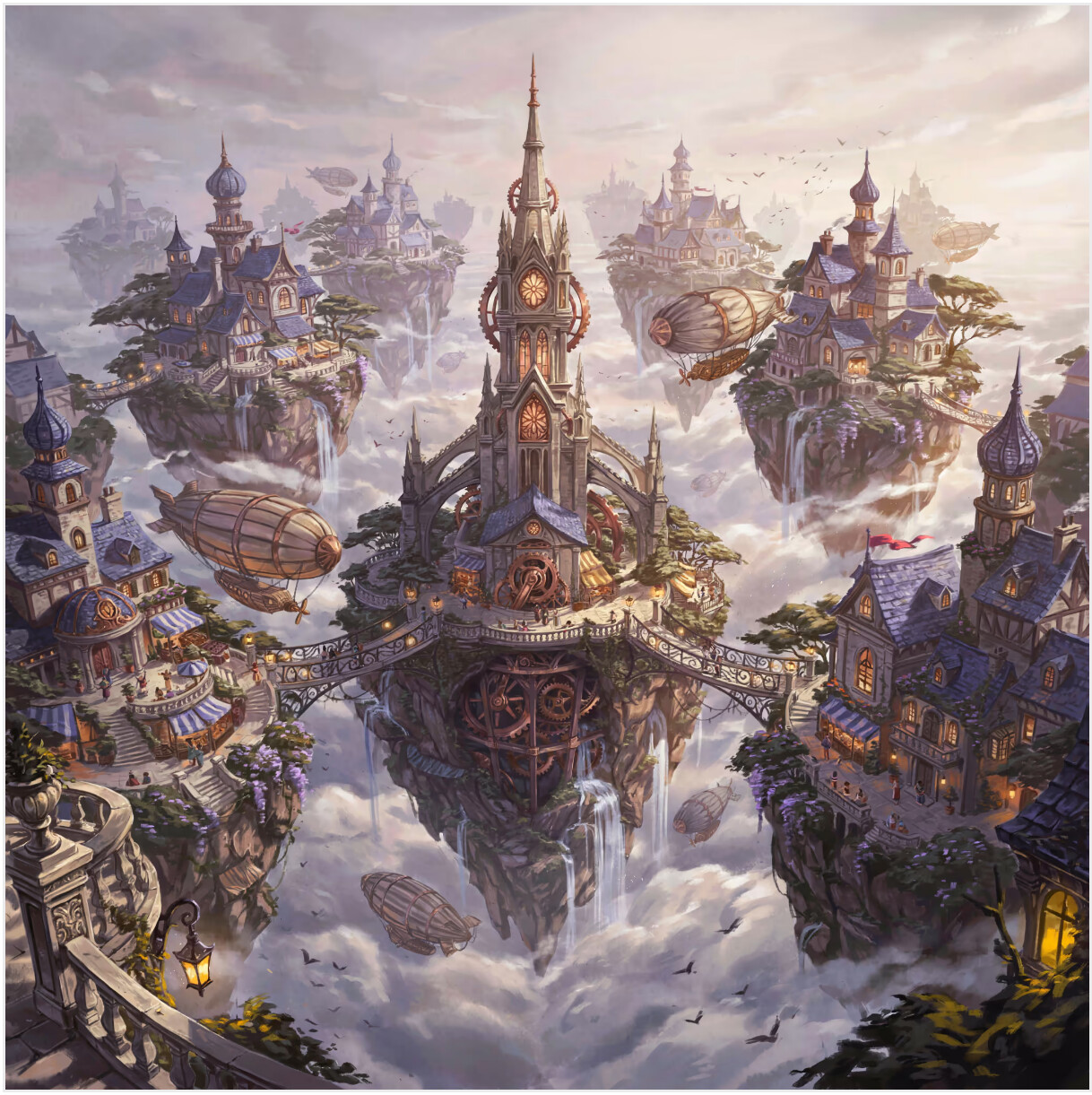}\caption{\#7A5C12, \#E6B422}\end{subfigure}
  \caption{Color palette control: the same prompt with three different
  \texttt{color\_palette} values.}
  \label{fig:palette}
\end{figure}

Figures~\ref{fig:examples} and~\ref{fig:palette} show samples grouped by capability. Every
image was generated with seed 0 from the fp8 checkpoint. Where shown, purple rectangles
are the bounding boxes requested in the prompt, overlaid for illustration.

\section{Resolution flexibility}

A single set of weights covers resolutions from 256 to 2048 pixels per side at flexible
aspect ratios; the noise schedule adjusts per resolution, so no dedicated model is needed
per format. Table~\ref{tab:res} lists common configurations.

\begin{table}[htbp]
  \centering
  \caption{Example output resolutions.}
  \label{tab:res}
  \begin{tabular}{ll}
    \toprule
    Use case & Resolution \\
    \midrule
    Square & 1024 $\times$ 1024 \\
    Landscape & 1536 $\times$ 1024 \\
    Portrait & 1024 $\times$ 1536 \\
    Widescreen & 1920 $\times$ 1088 \\
    Ultrawide & 2048 $\times$ 768 \\
    Phone wallpaper & 1024 $\times$ 1792 \\
    Social banner & 1584 $\times$ 396 \\
    \bottomrule
  \end{tabular}
\end{table}

\section{Safety}

The open weights ship with three layers of mitigation. Pre-training data is filtered
through NSFW classifiers across multiple categories before training. Post-training
procedures further reduce the probability of unsafe generations, including for prompts
that explicitly request them. At inference time, the reference pipeline screens every
prompt and every output with Hive moderation, and we require equivalent or stronger
filtering for any redistributed deployment.

\section{Release}

Weights, inference code, a full prompting guide and the sampler presets are public. The
nf4 checkpoint fits on a single 24\,GB GPU.

\begin{itemize}
  \item Weights (Hugging Face): fp8 at \url{https://huggingface.co/ideogram-ai/ideogram-4-fp8}
  and nf4 at \url{https://huggingface.co/ideogram-ai/ideogram-4-nf4}; collection at
  \url{https://huggingface.co/collections/ideogram-ai/ideogram-4}.
  \item Inference code: \url{https://github.com/ideogram-oss/ideogram4}.
  \item Prompting guide:
  \url{https://github.com/ideogram-oss/ideogram4/blob/main/docs/prompting.md}.
  \item Sampler presets and inference options:
  \url{https://github.com/ideogram-oss/ideogram4/blob/main/docs/inference.md}.
\end{itemize}

The inference code is released under the Apache 2.0 license and the model weights under
the Ideogram 4 Non-Commercial License
(\url{https://github.com/ideogram-oss/ideogram4/blob/main/model_licenses/LICENSE-IDEOGRAM-4-NON-COMMERCIAL}).

\clearpage
\bibliographystyle{plainnat}
\bibliography{refs}

\appendix

\section{Example prompts}
\label{app:prompts}

\begin{lstlisting}[style=json,caption={Prompt for Figure~\ref{fig:examples}(f): typed text elements with bounding boxes.},label={lst:poster}]
{
  "high_level_description": "A square typographic poster assembling six expressive words in wildly different lettering styles on a warm off-white paper ground, with oxblood blackletter, hairline vertical sans-serif, sage copperplate script, cyan pixel block, mustard marker brush, and navy serif caps filling the canvas.",
  "compositional_deconstruction": {
    "background": "Warm off-white cream paper ground filling the full square frame, edge-to-edge full-bleed composition with subtle deckled texture across the surface. Slight riso-print registration offset visible between some elements suggests analog print energy. No decorative borders, no drop shadows, no gradients — just the textured paper field carrying the typography.",
    "elements": [
      { "type": "text", "bbox": [20, 20, 540, 700], "text": "WILD",
        "desc": "Massive headline-sized chunky condensed blackletter display type dominating the upper-left quadrant, deep oxblood red ink with rough bleed edges at the stroke terminals. Stacked vertically with each letter on its own line, left-aligned, occupying roughly half the frame height." },
      { "type": "text", "bbox": [60, 870, 700, 980], "text": "SLOW",
        "desc": "Tall narrow word running vertically down the right edge of the frame, reading top-to-bottom. Hairline modern sans-serif, all caps, thin charcoal strokes, letters stacked one above the other, right-aligned to the frame edge." },
      { "type": "text", "bbox": [350, 250, 680, 780], "text": "softly",
        "desc": "Medium-large flowing copperplate calligraphy script swooping diagonally across the center of the frame from lower-left up to upper-right. Soft sage green ink, looping connected lowercase letterforms with an exaggerated tail flourish extending from the final 'y'." },
      { "type": "text", "bbox": [760, 40, 900, 420], "text": "PIXEL",
        "desc": "Pixelated blocky word built from square bitmap glyphs anchored in the lower-left corner. Electric cyan color, horizontal orientation, faint scanline shimmer across the glyph blocks, left-aligned." },
      { "type": "text", "bbox": [690, 560, 850, 900], "text": "LOUD",
        "desc": "Medium-sized hand-drawn marker word in uneven brushy strokes, mustard yellow with rough ink texture and visible dry-brush gaps. Tilted slightly off-axis clockwise in the mid-right area, all caps, centered within its zone." },
      { "type": "text", "bbox": [910, 600, 960, 970], "text": "STUDIO NINE",
        "desc": "Small ornate serif word tucked into the lower-right corner like a publisher's mark. Deep navy, tiny tracked caps with wide letter-spacing, horizontal, right-aligned to the frame edge." }
    ]
  }
}
\end{lstlisting}

\begin{lstlisting}[style=json,caption={Prompt for Figure~\ref{fig:examples}(g): object bounding boxes.},label={lst:livingroom}]
{
  "high_level_description": "A soft contemporary illustration of a cozy late-afternoon living room with a young woman curled sideways on a mustard-yellow sofa reading a paperback, a tall window to her right showing rooftops and a tree branch, a tabby cat asleep nearby, and warm daylight pouring across the rug.",
  "compositional_deconstruction": {
    "background": "Warm off-white interior walls in a cozy living room rendered in soft contemporary illustration style with clean confident linework, flat-but-warm color fills, and light cel-shading. A woven jute area rug anchors the seating arrangement, its edge slicing into the lower-left foreground. Daylight pours in from the right window casting a soft elongated rectangle of light across the rug and the woman's lap; the rest of the room sits in quiet ambient warmth. Palette of mustard yellow, cream, walnut brown, sage green, and pale sky blue. Slight paper-grain texture across the whole image.",
    "elements": [
      { "type": "obj", "bbox": [40, 660, 835, 990],
        "desc": "Tall floor-to-ceiling window filling the right third of the frame, thin black mullions dividing six panes in a 2x3 grid. Sheer white curtains pulled aside at each side. Through the glass: a leafy sage-green tree branch crossing the foreground pane, a row of red-tiled rooftops in the midground, and a pale sky-blue expanse above with two small dark birds drifting across." },
      { "type": "obj",
        "desc": "Framed botanical print mounted on the wall above the sofa, simple thin black rectangular frame around a cream background with a single sage-green leafy stem illustration centered inside." },
      { "type": "obj",
        "desc": "Mustard-yellow linen sofa anchored slightly left of center, low back and rounded arms, viewed in three-quarter front view facing the camera. Soft cel-shaded folds in the cushions, warm ambient tone across the body with a brighter patch where daylight falls." },
      { "type": "obj", "bbox": [295, 150, 660, 480],
        "desc": "Young woman seated sideways on the sofa, body angled toward the window at right, legs tucked under her. Soft brown hair loose over one shoulder, fair skin, wearing a cream cable-knit sweater and dark olive joggers, bare feet peeking out. Both hands hold an open paperback at chest height, head tilted down toward the page, gaze directed at the book. A soft rectangle of window light falls across her lap." },
      { "type": "obj", "bbox": [560, 535, 890, 655],
        "desc": "Small potted monstera beside the window on the floor, terracotta pot with a flared rim, broad split sage-green leaves rising upward and catching bright daylight along their upper edges." },
      { "type": "obj",
        "desc": "Round walnut coffee table in front of the sofa, rich brown wood grain visible on the top surface, slim tapered legs. On its surface: a half-full cream ceramic mug at the left, a small stack of three books in muted spines (sage, cream, walnut) at the back, and a brass candlestick holding a lit taper with a small warm flame at the right." },
      { "type": "obj", "bbox": [775, 90, 905, 340],
        "desc": "Tabby cat curled asleep on the jute rug near the woman's feet, orange-brown striped fur with darker bands, eyes closed, tail wrapped neatly around its front paws, body forming a compact oval." }
    ]
  }
}
\end{lstlisting}

\section*{Contributors}
\addcontentsline{toc}{section}{Contributors}

\paragraph{Machine learning.}
Jin Li, Mohammad Mahdi Abdollah Pour, Alexandre Araujo, Gian Favero, Farzad Beizaee, Xin Lei Lin,
Steven Caro, Juan Camilo Gamboa Higuera, Dan Butler, Jacob Lu, Sarah Vo,
Henry Wang, Nidhi Hegde

\paragraph{Serving.}
Melinda Lu, Fangjun Zhang, Jack Wang, Aaron Zhou

\paragraph{Product.}
Shayaan Ahmad Abdullah, Tom Skopek, Danny Kim, Fred Tran, Sean Song, Sambhav Khanna,
Bruce Huang

\paragraph{Launch and brand.}
Ryan Johnson, Marwan Genena, Ben Aratame, Nik Brovkin

\paragraph{Enterprise.}
Donna Chang, Josh Zwiebel, Matt McSpiritt

\paragraph{Leadership and operations.}
Shannon Levy, Shelly Liu, Mat Blumenthal, Anne Ngo, Tristan Francisco, Mohammad Nourozi

\end{document}